\documentclass[11pt,a4paper]{article}
\usepackage[margin=1in]{geometry}
\usepackage[T1]{fontenc}
\usepackage{lmodern}
\usepackage[centertags]{amsmath}
\usepackage{amssymb,amsfonts,amsthm}
\usepackage{graphicx}
\usepackage{array}
\usepackage{float}
\usepackage{xcolor}
\usepackage{booktabs}
\usepackage{multirow}
\usepackage{enumitem}
\PassOptionsToPackage{hyphens}{url}
\usepackage[colorlinks=true,linkcolor=blue!55!black,citecolor=blue!55!black,urlcolor=blue!55!black]{hyperref}
\hypersetup{
    pdftitle={Generalised Deep Null Space Networks with Variational Selection Operators},
    pdfauthor={Z. Lin, S. C. Tudosie, S. Arridge, Z. Kereta, M. Benning}
}

\newtheorem{definition}{Definition}
\newtheorem{proposition}{Proposition}
\newtheorem{theorem}{Theorem}

\newcommand{\K}{K} 
\newcommand{\Kadj}{K^*} 
\newcommand{\Kinv}{K^\dagger} 
\newcommand{\R}{\mathcal{R}} 
\newcommand{\N}{\mathcal{N}} 
\newcommand{\X}{\mathcal{X}} 
\newcommand{\Y}{\mathcal{Y}} 
\newcommand{\Fset}{\mathcal{F}} 
\newcommand{\Sop}{S} 
\newcommand{\Ttheta}{T_\theta} 
\newcommand{\Lamtheta}{\Lambda_\theta} 
\newcommand{\TV}{\mathrm{TV}} 

\title{\textbf{Generalised Deep Null Space Networks with Variational Selection Operators}}
\author{%
    Z.~Lin$^{1,*}$, S.~C.~Tudosie$^{1,*}$, S.~Arridge$^{1}$, \v{Z}.~Kereta$^{1}$ and M.~Benning$^{1}$\\[6pt]
    \small $^{1}$Department of Computer Science, University College London, London, UK\\
    \small $^{*}$Equal contribution (shared first authors)\\
    \small \texttt{sc.tudosie@ucl.ac.uk}
}
\date{}

\begin{document}

\maketitle

\begin{abstract}
Deep null space networks enforce exact data consistency in linear inverse problems by combining a baseline reconstruction with a learned null-space correction.
Classical formulations rely on the linear Moore--Penrose pseudoinverse, whose minimum-norm baseline induces strong operator-dependent artefacts for piecewise-smooth images, such as incoherent speckle in compressed single-pixel imaging and aliasing streaks in undersampled MRI, degrading performance under heavy compression and operator shifts.
We generalise deep null space networks to a Banach space setting using set-valued, non-linear variational selection operators, including total variation and learned convex ridge regularisers.
The resulting estimator guarantees unconditional data consistency for noise-free measurements and supports offline residual training without differentiating through an iterative solver.
On $90\%$ compressed single-pixel imaging and $4\times$ accelerated MRI, variational selection operators outperform Moore--Penrose baselines both in-distribution and under zero-shot forward-operator shifts while confining learned updates to the null space.
\end{abstract}

\section{Introduction} \label{sec:introduction}

Linear inverse problems arise across scientific and medical imaging, including single-pixel imaging (SPI) \cite{duarte2008single,tudosie2025learning} and accelerated magnetic resonance imaging (MRI) \cite{lustig2007sparse}, where an unknown image must be recovered from indirect and incomplete observations such as compressed linear projections or subsampled Fourier measurements.
Because the number of measurements is typically much smaller than the image dimension, the forward model possesses a non-trivial null space and reliable reconstruction requires structural prior information \cite{benning2018modern,engl1996regularization}.

Formally, the measurement process is modelled by a bounded linear forward operator $\K: \X \to \Y$ from a real Banach space $\X$ to a real Hilbert space $\Y$, so that an observation $f \in \Y$ satisfies $f = \K u^\dagger$, where $u^\dagger \in \X$ is an unknown ground truth.
When $\X$ is a Hilbert space, Deep Null Space Networks (DNSNs) \cite{schwab2019deep} ensure exact data consistency by combining the Moore--Penrose pseudoinverse baseline $\Kinv f$ with a learned correction $\Ttheta(f)$ projected onto the null space $\N(\K)$ via $I - \Kinv \K$, giving
\begin{equation*}
    \Gamma_\theta(f) = \Kinv f + (I - \Kinv \K)\Ttheta(f).
\end{equation*}
Because $\K \Kinv f = f$ for every $f \in \R(\K)$ and $\K(I - \Kinv \K) = 0$, the estimator satisfies $\K \Gamma_\theta(f) = f$ independently of the network parameters $\theta$.

Although this linear decomposition guarantees data consistency, relying on $\Kinv$ introduces serious drawbacks for image reconstruction.
The Moore--Penrose pseudoinverse selects the element of minimal Hilbert space norm, which is poorly suited to piecewise-smooth functions and generates pronounced artefacts that are strongly operator-dependent, for example incoherent speckle in compressed single-pixel imaging and aliasing streaks in undersampled MRI.
Because $\Ttheta$ must learn to correct the baseline $\Kinv f$ (typically by acting directly on $\Kinv f$), it spends substantial capacity suppressing artefacts tied to the training operator, degrading performance under heavy compression or test-time operator shifts (such as a new MRI sampling mask or a different single-pixel sensing matrix).
A related hybrid approach is pursued in \cite{bubba2019learning} for limited-angle computed tomography, where sparse shearlet inversion recovers visible wavefront-set components and a neural network predicts invisible shearlet coefficients; however, that splitting relies on the microlocal geometry of the Radon transform and does not algebraically enforce exact null-space consistency for general forward operators.

\begin{figure}[t]
\begin{center}
\includegraphics[width=0.92\linewidth]{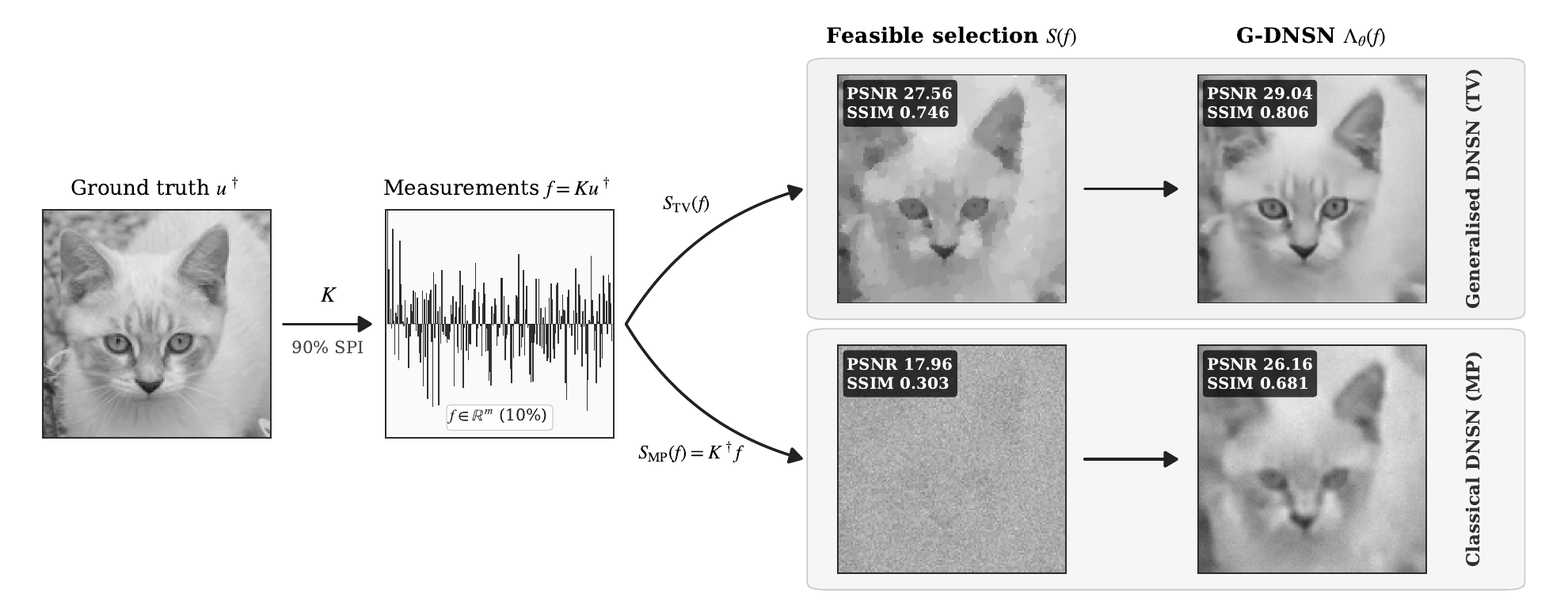}
\end{center}
\caption{Overview of the Generalised Deep Null Space Network (G-DNSN) on $90\%$-compressed single-pixel imaging.}
\label{fig:spi_intro_overview}
\end{figure}

We generalise the classical DNSN into a Generalised Deep Null Space Network (G-DNSN) by allowing non-linear variational selection operators $\Sop_J$ \cite{benning2018modern} in place of $\Kinv$.
These select data-consistent minimisers of a convex regulariser $J$ such as total variation ($\TV$) or a learned convex ridge regulariser (CRR).
Computed with respect to $\K$, $\Sop_J$ provides a prior-conforming baseline so that the learned null-space correction only recovers components suppressed by $J$, such as fine textures (Figure~\ref{fig:spi_intro_overview}).

\noindent Our main contributions are summarised as follows.
\begin{itemize}[nosep, leftmargin=1.8em]
    \item \emph{Set-valued variational estimator:} We generalise DNSNs to bounded linear operators from a Banach space to a Hilbert space via set-valued variational selection operators and prove unconditional data consistency.
    \item \emph{Offline residual training:} We formulate an offline residual training framework relative to pre-computed baselines, avoiding inner variational optimisation during training.
    \item \emph{Empirical validation under operator shifts:} We compare Moore--Penrose, $\TV$ and CRR baselines in $90\%$ compressed single-pixel imaging and $4\times$ accelerated MRI, both in-distribution and under zero-shot operator shifts.
\end{itemize}
The remainder of the paper is organised as follows.
Section~\ref{sec:variational_selection} formalises variational selection operators and summarises their iterative computation.
Section~\ref{sec:generalised_dnsn} defines the G-DNSN estimator, proves unconditional data consistency and presents offline residual training.
Section~\ref{sec:experiments} reports the numerical experiments, and Section~\ref{sec:conclusions} concludes with an outlook.

\section{Variational Selection Operators} \label{sec:variational_selection}

To extend deep null-space learning beyond Euclidean projections, we first formalise set-valued selection operators on the range of the forward model.
Throughout, $\X$ denotes a real Banach space with norm $\|\cdot\|_\X$ and $\Y$ denotes a real Hilbert space with norm $\|\cdot\|_\Y$ (written $\|\cdot\|$ when clear from context).
Complex-valued problems such as MRI are accommodated by identifying complex spaces with real spaces via real and imaginary components.

\begin{definition}[General Selection Operator {\cite[Def.~4.5]{benning2018modern}}]
\label{def:general_selection}
Let $\K: \X \to \Y$ be a bounded linear operator from a real Banach space $\X$ to a real Hilbert space $\Y$.
A set-valued mapping $\Sop: \R(\K) \rightrightarrows \X$ with non-empty values ($\Sop(f) \neq \emptyset$ for every $f \in \R(\K)$) is called a selection operator if for every $u \in \X$ it satisfies
\begin{equation}
    \label{eq:selection_condition}
    \Sop(\K u) \subset \{ u \} + \N(\K).
\end{equation}
\end{definition}

\noindent For any $f = \K u \in \R(\K)$ and every $v \in \Sop(f)$, condition \eqref{eq:selection_condition} states that $v - u \in \N(\K)$, so $\K(v - u) = 0$ and consequently
\begin{equation}
    \label{eq:data_consistency_S}
    \K v = f \quad \forall v \in \Sop(f), \; \forall f \in \R(\K).
\end{equation}
The operator $\Sop$ therefore maps every measurement $f \in \R(\K)$ to a non-empty subset of the affine feasible set $\Fset(f) := \{ v \in \X \mid \K v = f \}$.

\subsection{Variational Selection}

Variational selection chooses elements of $\Fset(f)$ that minimise a given regularisation functional.

\begin{definition}[Variational Selection Operator {\cite[Eq.~(5.2)]{benning2018modern}}]
\label{def:variational_selection}
Let $J: \X \to \mathbb{R} \cup \{+\infty\}$ be a proper, convex, lower semi-continuous functional. The variational selection operator associated with $J$ is the set-valued mapping $\Sop_J: \R(\K) \rightrightarrows \X$ defined as
\begin{equation}
    \label{eq:variational_selection_def}
    \Sop_J(f) := \operatorname*{argmin}_{u \in \X} \left\{ J(u) \quad \text{subject to} \quad \K u = f \right\}.
\end{equation}
\end{definition}

\noindent In \cite[Eq.~(5.2)]{benning2018modern}, variational selection is formulated over all minimisers of a general data-fidelity functional.
Definition~\ref{def:variational_selection} enforces exact data-consistency via $\K u = f$.
Under suitable conditions on $J$ and $\K$, existence of a minimiser in \eqref{eq:variational_selection_def} is guaranteed \cite{benning2018modern}.

\begin{proposition}[Variational Admissibility]
\label{prop:variational_admissibility}
Suppose $\Sop_J(f) \neq \emptyset$ for every $f \in \R(\K)$, meaning that \eqref{eq:variational_selection_def} admits at least one minimiser for every $f \in \R(\K)$.
Then $\Sop_J$ is a selection operator in the sense of Definition~\ref{def:general_selection}.
\end{proposition}

\begin{proof}
Let $u \in \X$ be arbitrary and set $f = \K u \in \R(\K)$.
For any $v \in \Sop_J(f)$, feasibility in \eqref{eq:variational_selection_def} gives $\K v = f = \K u$, whence $\K(v - u) = 0$ and therefore $v \in \{ u \} + \N(\K)$.
Since $v \in \Sop_J(\K u)$ was arbitrary, we obtain $\Sop_J(\K u) \subset \{ u \} + \N(\K)$, verifying \eqref{eq:selection_condition}.
\end{proof}

\subsection{Algorithmic Computation of Non-Linear Selection Operators}
\noindent Particular choices of $J$ require different treatment and promote different properties.
\begin{itemize}[nosep, leftmargin=1.8em]
    \item \emph{Moore--Penrose (MP) pseudoinverse ($\Sop_{\mathrm{MP}}$):} When $\X$ is a Hilbert space, $J(u) = \frac{1}{2}\|u\|_\X^2$ yields the singleton linear selection operator $\Sop_{\mathrm{MP}}(f) = \{ \Kinv f \}$, selecting the minimal-norm feasible element (the $\ell^2$-norm in finite dimensions).
    \item \emph{Total variation ($\Sop_{\TV}$):} Taking $J(u) = \TV(u)$ \cite{rudin1992nonlinear} on $\mathrm{BV}(\Omega)$, or the discrete isotropic total variation seminorm in finite dimensions, gives the edge-preserving non-linear selection operator $\Sop_{\TV}(f) = \operatorname*{argmin}_{u \in \X} \{ \TV(u) \text{ subject to } \K u = f \}$.
    \item \emph{Learned convex regularisers ($\Sop_{\mathrm{CRR}}$):} Smooth learned convex penalties such as a pretrained CRR $J_{\mathrm{CRR}}$ \cite{goujon2023neural} mitigate $\TV$ staircasing while retaining convexity.
\end{itemize}

Because Definitions~\ref{def:general_selection} and \ref{def:variational_selection} are set-valued, non-strictly convex functionals such as $\TV$ and $J_{\mathrm{CRR}}$ provide feasible selection for any admissible minimiser of \eqref{eq:variational_selection_def}.
Numerically however, a solver returns one (approximate) representative of $\Sop_J(f)$.

Moreover, unlike $\Sop_{\mathrm{MP}}$, elements of $\Sop_{\TV}(f)$ and $\Sop_{\mathrm{CRR}}(f)$ require iterative solvers built on exact orthogonal projection onto $\Fset(f)$, $\Pi_{\Fset(f)}(v) = v - \Kinv(\K v - f)$, with $\Kinv = \Kadj$ when $\K \Kadj = I$ (on-grid MRI, scrambled Hadamard) and $\Kinv = \Kadj(\K \Kadj)^{-1}$ for general full-row-rank $\K$ (Gaussian sensing).
For $\Sop_{\TV}(f)$ on $\X = \mathbb{C}^{n_1 \times n_2}$ (or $\mathbb{R}^{n_1 \times n_2}$), we apply isotropic $\TV$ channelwise to the real and imaginary parts in the complex case, writing the saddle-point form $\min_{u \in \X} \max_{z \in B_1} \langle D u, z \rangle + \chi_{\{0\}}(f - \K u)$ (discrete gradient $D$, dual unit $\ell^{2,\infty}$-ball $B_1$, constraint indicator $\chi_{\{0\}}$) and solving it via projected Primal-Dual Hybrid Gradient (PDHG) \cite{chambolle2011first,esser2010general} applying $\Pi_{\Fset(f)}$ after each primal update.
For $\Sop_{\mathrm{CRR}}(f)$, the pretrained regulariser $J_{\mathrm{CRR}}$ \cite{goujon2023neural} (likewise applied channelwise to real and imaginary parts in the complex case) has a Lipschitz gradient and is minimised by projected FISTA \cite{beck2009fast} with adaptive gradient restart \cite{odonoghue2015adaptive}.
Because $\Pi_{\Fset(f)}$ is applied at each primal step, the returned representative $u^0$ satisfies $\K u^0 = f$ up to floating-point precision regardless of the stopping tolerance on $J$.
Implementation details and pseudocode are provided online.\footnote{\url{https://github.com/model-based-and-data-driven-inversion/generalised-deep-nullspace-networks}}

\section{Generalised Deep Null Space Networks} \label{sec:generalised_dnsn}

Building on the variational selection operators of Section~\ref{sec:variational_selection}, we now define the set-valued G-DNSN estimator, establish its unconditional data consistency and derive an offline residual training formulation.

\subsection{Estimator Definition and Exact Consistency}

Let $\Ttheta: \Y \to \X$ be a parameterised neural network.
Rather than requiring a Hilbert space $\X$ and decomposing reconstructions through the Euclidean projection $I - \Kinv \K$, we define the generalised reconstruction estimator using a set-valued selection operator $\Sop$.

\begin{definition}[Generalised Deep Null Space Estimator]
\label{def:generalised_dnsn}
Let $\Sop: \R(\K) \rightrightarrows \X$ be a set-valued selection operator satisfying Definition~\ref{def:general_selection}, and let $\Ttheta: \Y \to \X$ be a parameterised mapping.
We define the set-valued generalised Deep Null Space Network $\Lamtheta: \R(\K) \rightrightarrows \X$ via the Minkowski sum
\begin{equation}
    \label{eq:gen_architecture}
    \Lamtheta(f) := \Sop(f) + \{ \Ttheta(f) \} - \Sop(\K \Ttheta(f)).
\end{equation}
\end{definition}

\noindent For $\Sop(y)=\{\Kinv y\}$, \eqref{eq:gen_architecture} gives $\Lamtheta(f)=\{\Gamma_\theta(f)\}$, recovering the classical DNSN of Section~\ref{sec:introduction}.
Defining $P_{\N(\K)}^{\Sop}(w) := \{ w \} - \Sop(\K w) = \{ w - v \mid v \in \Sop(\K w) \}$, the estimator reads $\Lamtheta(f) = \Sop(f) + P_{\N(\K)}^{\Sop}(\Ttheta(f))$.
By \eqref{eq:selection_condition}, $P_{\N(\K)}^{\Sop}(w)$ is a non-empty subset of $\N(\K)$ for every $w \in \X$, extracting null-space components of $\Ttheta(f)$ relative to $\Sop$.
Moreover, if $0 \in \Sop(0)$, then $z \in P_{\N(\K)}^{\Sop}(z)$ for every $z \in \N(\K)$ and $P_{\N(\K)}^{\Sop}(w) \subset P_{\N(\K)}^{\Sop}(P_{\N(\K)}^{\Sop}(w))$ (applied elementwise), with idempotence whenever $\Sop(0) = \{0\}$.
In numerical practice, one evaluates $\Lamtheta(f)$ by selecting representatives $v_1 \in \Sop(f)$ and $v_2 \in \Sop(\K \Ttheta(f))$ and forming $v_1 + \Ttheta(f) - v_2 \in \Lamtheta(f)$.

\begin{theorem}[Unconditional Data Consistency]
\label{thm:data_consistency}
Let $f \in \R(\K)$ and let $\Sop: \R(\K) \rightrightarrows \X$ be any set-valued selection operator satisfying Definition~\ref{def:general_selection}.
Then for any mapping $\Ttheta: \Y \to \X$ and any parameter vector $\theta$, the set $\Lamtheta(f)$ is non-empty and every reconstruction $u \in \Lamtheta(f)$ satisfies $\K u = f$.
\end{theorem}

\begin{proof}
Set $y := \K \Ttheta(f) \in \R(\K)$.
Because both $f$ and $y$ lie in $\R(\K)$, Definition~\ref{def:general_selection} ensures that $\Sop(f)$ and $\Sop(y)$ are non-empty, and hence $\Lamtheta(f)$ is non-empty.
Let $u \in \Lamtheta(f)$ be arbitrary.
By \eqref{eq:gen_architecture}, there exist $v_1 \in \Sop(f)$ and $v_2 \in \Sop(y)$ such that $u = v_1 + \Ttheta(f) - v_2$.
Property \eqref{eq:data_consistency_S} yields $\K v_1 = f$ and $\K v_2 = y = \K \Ttheta(f)$.
Applying the linear operator $\K$ therefore gives
\begin{equation*}
    \K u = \K v_1 + \K \Ttheta(f) - \K v_2 = f + \K \Ttheta(f) - \K \Ttheta(f) = f,
\end{equation*}
which concludes the proof.
\end{proof}

\subsection{Offline Residual Training}

For each training pair $(u_j^\dagger,f_j)$ with $f_j=\K u_j^\dagger$, we pre-compute a baseline $u_j^0\in\Sop_J(f_j)$.
Since $\K u_j^0=f_j$, the residual $r_j^\dagger:=u_j^\dagger-u_j^0$ lies in $\N(\K)$.
In a general Banach space, we can fit these residuals by minimising the surrogate loss $\frac{1}{N_{\mathrm{train}}}\sum_{j=1}^{N_{\mathrm{train}}}\ell(\Ttheta(f_j),r_j^\dagger)$, where $\ell:\X\times\X\to\mathbb{R}_{\geq 0}$.
If $\Ttheta(f_j)=r_j^\dagger$, then $\K\Ttheta(f_j)=0$, so $u_j^\dagger\in\Lamtheta(f_j)$ by \eqref{eq:gen_architecture} provided $0\in\Sop_J(0)$.

In Section~\ref{sec:experiments}, we vary the baseline selection operator while keeping the Moore--Penrose null-space projection fixed for each $\K$.
In finite-dimensional Hilbert spaces, we apply an image-to-image network $U_\theta:\X\to\X$ to the baseline $u^0$ computed from $f$ and set $\Ttheta(f):=(I-\Kinv\K)U_\theta(u^0)$.
This yields
\begin{equation}
    \label{eq:single_valued_estimator}
    \hat{u}_\theta(f) := u^0 + (I - \Kinv \K)U_\theta(u^0).
\end{equation}
Since $\K\Ttheta(f)=0$, we can choose $v_2=0$ in \eqref{eq:gen_architecture} whenever $0\in\Sop_J(0)$, avoiding a second variational solve.
With $v_1=u^0\in\Sop_J(f)$, this gives $\hat{u}_\theta(f)\in\Lamtheta(f)$.
For any feasible baseline, even an approximate minimiser, $\K\hat{u}_\theta(f)=\K u^0=f$.
The projection fixes $u^\dagger-u^0\in\N(\K)$, so $U_\theta(u^0)=u^\dagger-u^0$ suffices for exact recovery.

Pre-computing the baselines allows $U_\theta$ to be trained without differentiating through the solver via
\begin{equation}
    \label{eq:training_loss}
    \min_\theta \; \frac{1}{N_{\mathrm{train}}} \sum_{j=1}^{N_{\mathrm{train}}} \Bigl[ \alpha\,\|\hat{u}_\theta(f_j) - u_j^\dagger\|_1 + (1 - \alpha)\bigl(1 - \mathrm{SSIM}(\hat{u}_\theta(f_j),\, u_j^\dagger)\bigr) \Bigr],
\end{equation}
where $\alpha \in [0, 1]$ balances the $\ell^1$ error against the structural similarity index (SSIM) \cite{wang2004image}.
Substituting \eqref{eq:single_valued_estimator} simplifies the $\ell^1$ term directly to $\|(I - \Kinv \K)U_\theta(u_j^0) - r_j^\dagger\|_1$, penalising the projected null-space residual, whereas the SSIM term compares the full reconstructed and reference images.

\section{Numerical Experiments} \label{sec:experiments}
In the classical DNSN, the Moore--Penrose pseudoinverse defines both the minimum-norm baseline and the null-space projection.
In our G-DNSN experiments on SPI and accelerated single-coil MRI,
we retain this projection but also consider baselines that minimise $\TV$ or CRR subject to data consistency.
We train a network for each baseline using the reconstruction loss in \eqref{eq:training_loss}.

\begin{table}[!t]
\centering
\caption{Test-set reconstruction statistics (mean $\pm$ std over $100$ test images) for SPI ($90\%$ compression, AFHQ-Cat) and $4\times$ accelerated single-coil MRI (IXI T2 Brain). Models are trained on a single forward operator (in-distribution) and evaluated zero-shot under an unseen forward operator (shift); exact data consistency $\K \hat{u}_\theta(f) = f$ holds by construction up to solver and floating-point precision. Best G-DNSN metrics per block are in \textbf{bold}.}
\vspace{4pt}
\label{tab:test_results}
\resizebox{\linewidth}{!}{%
\begin{tabular}{llccccc}
\toprule
& & & \multicolumn{2}{c}{Selection $u^0 \in \Sop(f)$} & \multicolumn{2}{c}{G-DNSN $\hat{u}_\theta(f)$} \\
\cmidrule(lr){4-5} \cmidrule(lr){6-7}
Problem & Forward operator & Selection operator & PSNR & SSIM & PSNR & SSIM \\
\midrule
\multirow{3}{*}{SPI ($90\%$)} & \multirow{3}{*}{Scrambled Hadamard (no shift)} & CRR & $25.51 \pm 2.48$ & $0.701 \pm 0.081$ & $\mathbf{26.08} \pm 2.63$ & $\mathbf{0.733} \pm 0.078$ \\
 &  & TV & $24.43 \pm 2.41$ & $0.643 \pm 0.092$ & $25.45 \pm 2.59$ & $0.702 \pm 0.081$ \\
 &  & MP & $14.06 \pm 2.08$ & $0.182 \pm 0.054$ & $23.28 \pm 2.05$ & $0.591 \pm 0.072$ \\
\midrule
\multirow{3}{*}{SPI ($90\%$)} & \multirow{3}{*}{Gaussian (shift)} & CRR & $25.06 \pm 2.39$ & $0.682 \pm 0.078$ & $25.12 \pm 2.54$ & $\mathbf{0.705} \pm 0.075$ \\
 &  & TV & $24.43 \pm 2.40$ & $0.643 \pm 0.092$ & $\mathbf{25.38} \pm 2.55$ & $0.701 \pm 0.081$ \\
 &  & MP & $7.07 \pm 1.67$ & $0.041 \pm 0.019$ & $15.69 \pm 1.27$ & $0.230 \pm 0.038$ \\
\midrule
\multirow{3}{*}{MRI ($4\times$)} & \multirow{3}{*}{1D Cartesian (no shift)} & CRR & $27.48 \pm 1.37$ & $0.835 \pm 0.029$ & $\mathbf{32.15} \pm 1.67$ & $\mathbf{0.944} \pm 0.015$ \\
 &  & TV & $26.71 \pm 1.43$ & $0.792 \pm 0.032$ & $31.31 \pm 1.67$ & $0.930 \pm 0.017$ \\
 &  & MP & $22.05 \pm 1.00$ & $0.527 \pm 0.040$ & $30.31 \pm 1.53$ & $0.908 \pm 0.022$ \\
\midrule
\multirow{3}{*}{MRI ($4\times$)} & \multirow{3}{*}{Radial spokes (shift)} & CRR & $30.87 \pm 1.71$ & $0.885 \pm 0.035$ & $\mathbf{31.61} \pm 1.66$ & $\mathbf{0.869} \pm 0.029$ \\
 &  & TV & $29.28 \pm 1.76$ & $0.810 \pm 0.055$ & $30.29 \pm 1.71$ & $0.846 \pm 0.041$ \\
 &  & MP & $24.03 \pm 0.98$ & $0.431 \pm 0.033$ & $25.80 \pm 0.99$ & $0.521 \pm 0.025$ \\
\bottomrule
\end{tabular}%
}
\end{table}

\subsection{Experimental Setup}
\label{sec:exp_setup}

\begin{figure}[!t]
\centering
\includegraphics[width=0.88\linewidth]{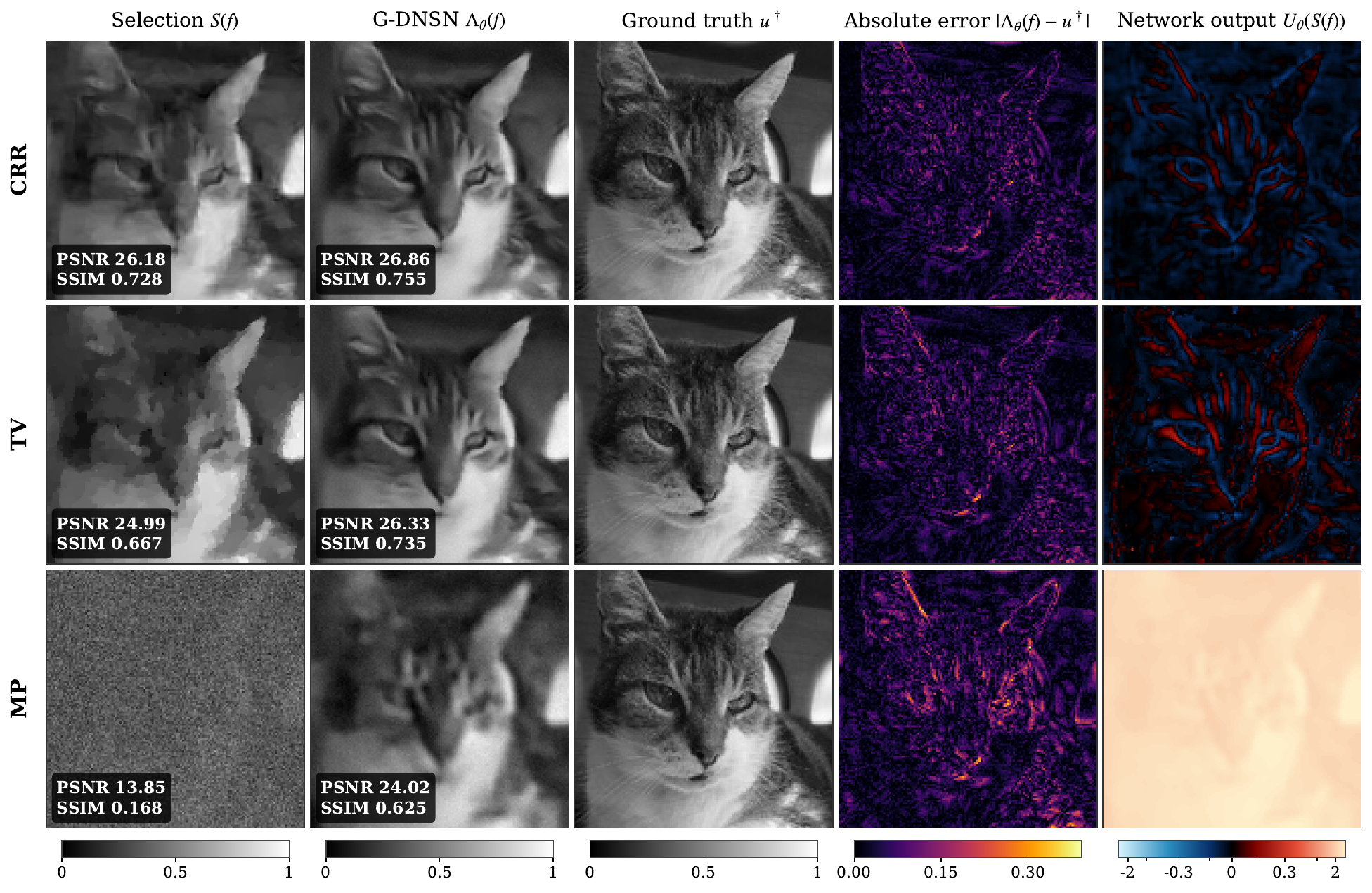}
\vspace{12pt}
\caption{SPI ($90\%$ compression): trained and tested with scrambled Hadamard $\K$.}
\label{fig:spi90_scrambled_hadamard}
\end{figure}

In both problems, each model is trained under a single fixed forward operator and evaluated both in-distribution and \emph{zero-shot} (without retraining) under an unseen forward operator.
Metrics are reported as mean $\pm$ standard deviation of peak signal-to-noise ratio (PSNR) and SSIM over $N_{\mathrm{test}} = 100$ strictly held-out test images.

\paragraph{Single-Pixel Imaging.}
We use greyscale $128 \times 128$ centre-cropped images from AFHQ-Cat \cite{choi2020stargan} ($N_{\mathrm{train}} = 5{,}000$, $N_{\mathrm{test}} = 100$) at $90\%$ compression ($m = 1{,}638$ measurements).
Training uses a scrambled Walsh--Hadamard operator $\K_{\mathrm{scr}} u = R_m P_{\mathrm{row}} H P_{\mathrm{col}} \mathrm{vec}(u)$, where $H$ is the orthonormal Walsh--Hadamard matrix, $P_{\mathrm{col}}, P_{\mathrm{row}}$ are fixed-seed permutations and $R_m$ selects $m$ rows ($\K_{\mathrm{scr}}\K_{\mathrm{scr}}^* = I_m$).
For zero-shot operator-shift testing, $\K_{\mathrm{scr}}$ is replaced at inference time by an i.i.d.\ Gaussian sensing matrix $\K_{\mathrm{gauss}}$ with entries drawn from $\mathcal{N}(0, 1/m)$, whose exact pseudoinverse follows Section~\ref{sec:variational_selection}.

\paragraph{Accelerated Single-Coil MRI.}
We use $128 \times 128$ axial T2-weighted brain slices from IXI \cite{ixi} ($16$ slices per 3D volume, $N_{\mathrm{train}} = 9{,}000$, $N_{\mathrm{test}} = 100$ from disjoint subjects, per-slice max-normalised to $[0, 1]$) as two-channel real/imaginary tensors, with $\K = M \mathcal{F}$ (unitary 2D DFT $\mathcal{F}$ and binary $k$-space sampling mask $M$) at $4\times$ acceleration ($\approx 25\%$ sampled, $8\%$ fully sampled centre).
Models are trained on a fixed 1D vertical Cartesian mask and tested zero-shot on an unseen binary Cartesian-grid mask approximating equiangular \emph{radial spokes} at matched sampling rate ($\K \Kadj = I$).

\paragraph{Selection Solvers, Network Architecture and Training.}
For each problem we compare $\Sop_{\mathrm{MP}}$, $\Sop_{\TV}$ (projected PDHG, up to $500$ iterations) and $\Sop_{\mathrm{CRR}}$ (restarted projected FISTA with pretrained CRR \cite{goujon2023neural} at noise level $\sigma = 5$, up to $150$ iterations), both at relative step tolerance $10^{-4}$.
For each selection operator $\Sop_J$, we use the corresponding solver output $u^0$ in \eqref{eq:single_valued_estimator}.
The network $U_\theta$ is a 4-level U-Net \cite{ronneberger2015unet} with channel widths $(c, 2c, 4c, 8c, 16c)$, replicate padding, per-channel PReLU activations \cite{he2015delving}, lossless orthonormal 2D Haar wavelet downsampling/upsampling (DWT/IDWT) \cite{liu2018multilevel}, and residual \emph{spectral-spatial blocks} \cite{chi2020fast} combining a local $3\times 3$ spatial convolution in parallel with a global $1\times 1$ 2D real-FFT convolution; the final $1\times 1$ convolution is zero-initialised so that $\hat{u}_\theta(f) = u^0$ at initialisation.
We set $c = 16$ with spectral-spatial blocks at all levels for SPI ($5.08\,\mathrm{M}$ parameters) and $c = 32$ at the input and bottleneck for 2-channel MRI ($17.20\,\mathrm{M}$ parameters).
All models are trained for $10$ epochs with AdamW \cite{loshchilov2019decoupled} (learning rate $5 \times 10^{-4}$ cosine-annealed to $10^{-5}$, weight decay $10^{-4}$, batch size $32$) using offline pre-computed triples $(u_j^\dagger, f_j, u_j^0)$ and \eqref{eq:training_loss} with $\alpha = 0.8$.
For MRI, the training loss in \eqref{eq:training_loss} is evaluated directly on the two-channel real/imaginary tensors, whereas test-set PSNR and SSIM are reported on the clamped magnitude images.

\subsection{Experimental Results}

Table~\ref{tab:test_results} summarises test-set performance across all four operator configurations and highlights two main findings.
First, \emph{stronger selection operators improve in-distribution reconstructions}: on both training operators, G-DNSN improves upon every baseline while preserving the ordering $\mathrm{CRR} > \mathrm{TV} > \mathrm{MP}$ in PSNR and SSIM, with CRR G-DNSN outperforming classical MP DNSN by $2.80\,\mathrm{dB}$ on SPI and $1.84\,\mathrm{dB}$ on Cartesian MRI.
Second, \emph{variational selection drives zero-shot robustness to operator shift}: under unseen operators, MP DNSN drops by $7.59\,\mathrm{dB}$ on Gaussian SPI and $4.51\,\mathrm{dB}$ on radial MRI as its network overfits to the artefact structure of the training operator's $\Kinv f$.
By contrast, $\TV$ and CRR G-DNSN remain stable, outperforming MP by $9.43\text{--}9.69\,\mathrm{dB}$ on Gaussian SPI and $4.49\text{--}5.81\,\mathrm{dB}$ on radial MRI.
Under radial MRI shift, $\TV$ G-DNSN improves both PSNR and SSIM over $\Sop_{\TV}$, whereas CRR G-DNSN attains the highest overall metrics despite a modest SSIM reduction relative to its strong $\Sop_{\mathrm{CRR}}$ baseline.

\begin{figure}[!t]
\centering
\includegraphics[width=0.88\linewidth]{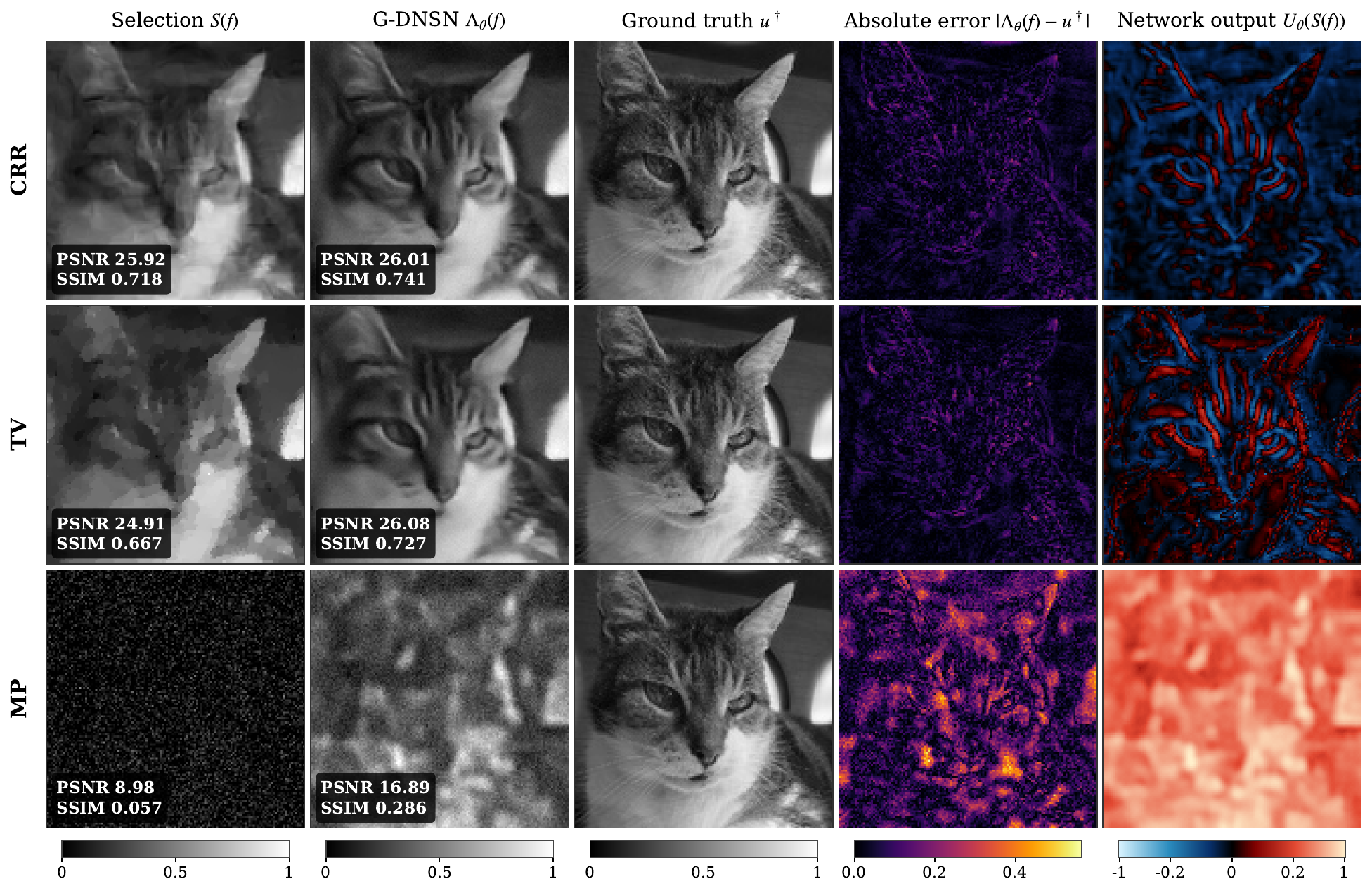}
\vspace{12pt}
\caption{Zero-shot SPI reconstructions ($90\%$ compression): trained on scrambled Hadamard and tested on a Gaussian matrix $\K$.}
\label{fig:spi90_gaussian_seed1}
\end{figure}

\begin{figure}[!t]
\centering
\includegraphics[width=0.88\linewidth]{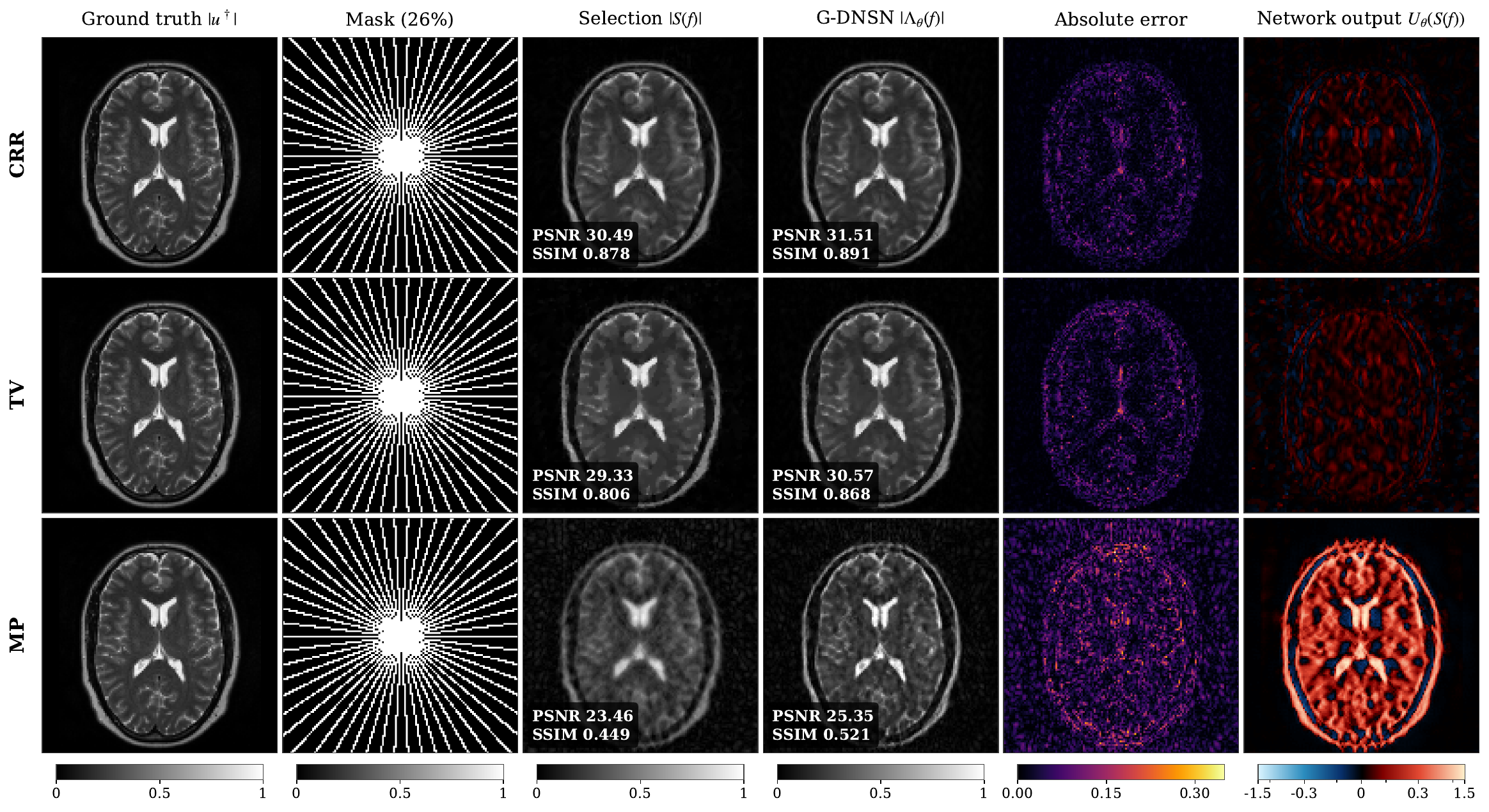}
\vspace{12pt}
\caption{Zero-shot MRI reconstructions ($4\times$ acceleration): trained on 1D vertical Cartesian masks and tested on radial spokes.}
\label{fig:mri_brain_x4_radial}
\end{figure}

\paragraph{Qualitative comparison.}
Figures~\ref{fig:spi90_scrambled_hadamard}--\ref{fig:mri_brain_x4_radial} show test reconstructions (with column headers $\Sop(f)$, $\Lamtheta(f)$ denoting the computed representatives $u^0$, $\hat{u}_\theta(f)$).
On in-distribution SPI (Figure~\ref{fig:spi90_scrambled_hadamard}), $\Sop_{\mathrm{MP}}(f)$ exhibits severe speckle, $\Sop_{\TV}(f)$ recovers coarse geometry with staircasing, and $\Sop_{\mathrm{CRR}}(f)$ yields a smooth estimate; G-DNSN then restores fur and whisker detail for $\TV$ and CRR while MP stays blurred.
Under zero-shot Gaussian SPI shift (Figure~\ref{fig:spi90_gaussian_seed1}), MP collapses into severe artefacts whereas $\TV$ and CRR remain virtually unchanged; likewise, under zero-shot radial MRI shift (Figure~\ref{fig:mri_brain_x4_radial}), MP retains pronounced streak artefacts while $\TV$ and CRR preserve sharp cortical detail.
Across all three figures, the rightmost column ($U_\theta$) clarifies the mechanism: for $\TV$ and CRR, $U_\theta$ is sparse and localised on fine textures, whereas for MP it carries large amplitude across the whole image, reflecting a network performing global inversion and hence sensitive to changes in $\K$.

\section{Conclusions and Outlook} \label{sec:conclusions}

We generalised deep null space networks to bounded linear operators from a Banach space $\X$ to a Hilbert space $\Y$ using set-valued convex variational selection operators, covering total variation and learned convex regularisers such as CRR \cite{goujon2023neural}.
The resulting estimator guarantees unconditional data consistency for noise-free measurements and supports offline residual training.
Across $90\%$ compressed SPI and $4\times$ accelerated MRI (Table~\ref{tab:test_results}), $\TV$ and CRR selection operators consistently outperform Moore--Penrose baselines both in-distribution and under zero-shot operator shifts by confining the network to fine-scale null-space refinement.

Beyond the noise-free regime, handling noisy measurements $f^\delta = \K u^\dagger + \eta$ ($\|\eta\|_\Y \le \delta$) requires replacing exact selection by Morozov-type discrepancy regularisation operators \cite{benning2018modern}, related to data-proximal null-space constraints \cite{goppel2023data}, to avoid overfitting perturbations.
Exploring distinct baseline and projection selection operators and broader learned convex priors remains work for the future.

\section*{Acknowledgements}
SCT acknowledges support from UKRI grant EP/X030733/1 and the European Union grant GA101072354.
SA and MB acknowledge support from the EPSRC Maths4DL grant \emph{The Mathematics of Deep Learning}, grant reference EP/V026259/1 (UKRI project reference UKRI11157); MB acknowledges support from Google through complimentary upgraded access to Google Antigravity for scientific workflows.
ZK acknowledges support from the EPSRC grant EP/X010740/1.

\end{document}